\documentclass[10pt]{article}
\usepackage[a4paper,margin=23mm]{geometry}

\usepackage{booktabs,amsmath,hyperref}

\usepackage{xcolor,fancyhdr}
\definecolor{ink}{HTML}{163C51}
\hypersetup{colorlinks=true,urlcolor=ink,citecolor=ink}
\title{Can a Contract Extraction System Match or Exceed Frontier Models' Scores at a Small Fraction of the Cost? A Benchmark on Brazilian Portuguese Contracts and Amendments}
\author{Wendell dos Santos Souza}
\begin{document}
{\color{ink}\LARGE\bfseries Can a Contract Extraction System Match or Exceed Frontier Models' Scores at a Small Fraction of the Cost?\par}
{\large A Benchmark on Brazilian Portuguese Contracts and Amendments\par}
\medskip
\textbf{Wendell dos Santos Souza} \quad Atrix Core Tecnologia Ltda., Brazil\\
\href{mailto:wendell@atrixcore.com}{wendell@atrixcore.com}
\section*{Abstract}
Contrix achieved the highest weighted score (90.19\%) and the lowest estimated inference cost (USD~0.20) among four systems extracting structured information from Brazilian Portuguese contracts. The three frontier model configurations scored 89.13--89.81\% at USD~1.88--4.29 for the same workload. At the reported token rates, Contrix cost 89.6--95.4\% less. It also led on strict field accuracy, with 87.73\% against 86.52--87.12\%.

The Contrix Contract Benchmark evaluates 44 fields in each of 30 synthetic contracts, including 20 with amendments. Contrix, a specialized system using open-weight models, ranked first in both gradings of the same responses. Its weighted score remained highest after excluding the six families represented in eight tuning cases. Developers also evaluated changes on the full set. The paired family intervals include zero, so the observed lead does not establish statistical superiority. The comparison shows that a specialized workflow can achieve competitive scores at substantially lower inference cost on this task.
\section{Research question}
An amendment may change a price without changing the payment schedule. A reviewer needs the new price and the original schedule in the same record. Retrieving either document alone cannot supply both. How much does it cost to recover the operative terms across documents, and how accurately can a specialized system do so?

We study this question at the level of a completed record. The Contrix Contract Benchmark (CCB) combines a common reference date with field-level scoring and token costs for the entire workload. We compare scores with and without partial credit and examine how the ranking changes when we exclude cases used in development. The scope is structured extraction, excluding conversational questions and legal advice.
\section{Related work}
CUAD provides expert annotations for contract review \cite{hendrycks2021}. LegalBench spans diverse legal reasoning tasks \cite{guha2023}, while LegalBench-RAG evaluates retrieval of supporting passages \cite{pipitone2024}. CCB asks how a set of passages translates into a single dated record in Brazilian Portuguese. A correct record may draw on the original agreement for one field and an amendment for another.
\newpage
\section{Corpus and extraction protocol}
The H03 matrix package contains 30 original contracts in 15 families of two variants each. Ten cases consist of an original alone and 20 pair an original with one amendment. We checked the SHA-256 digest of each of the 50 supplied PDFs against the package manifest. Together they span 80 pages. The documents are synthetic and were created with AI assistance. They contain no sample of client transactions.

The task specifies 1 May 2027, inclusive, using Bras\'ilia time (BRT, UTC$-$03:00) as the reference date. Each case requires one structured record. For every field, the system must provide a value, a status and a source identifying the document and clause, with a page where available. The instructions distinguish contractual silence from express negation, missing information and an infeasible calculation. A calculation must cite its operands. Unresolved conflicts must be flagged.

\begin{center}
\small
\begin{tabular*}{\linewidth}{@{\extracolsep{\fill}}lr lr@{}}
\toprule
Field group & Count & Field group & Count\\\midrule
Identification &6& Protective clauses &10\\
Term and status &5& Price adjustment &5\\
Termination and penalties &5& Monetary values &3\\
Renewal &3& Payment &3\\
Service levels &2& Deliverables &2\\\bottomrule
\end{tabular*}
\end{center}
The 44 fields give 1,320 contract--field pairs per system. The earlier 300-question design is excluded. With equal cell weights, the ten protective fields contribute five times as much to the total as the two service-level fields. The total therefore reflects this schema's composition.
\section{System configurations and grading}
On 16 December 2026, between approximately 22:40 and 23:15 BRT, the operator ran all four configurations afresh with code fixed for the run. Contrix uses open-weight models licensed for commercial use without a license fee. It processes the original PDFs using multiple internal calls per case, whereas each baseline makes a single call per case. It retries malformed JSON. The retry count was not recorded.

The three baselines shared one text extraction of each case, a common schema and instructions, with one call per case and no retries. Opus 5.5 and Sonnet 4.6 used temperature zero. Astra (GPT-6.2) used medium reasoning effort with no temperature setting. This design compares complete workflows. It cannot isolate the effects of ingestion, model choice and call structure. Only Contrix could retry malformed outputs. We could not quantify the effect of that difference on reliability or cost.

A separate grader compares values directly where possible. Otherwise an automated semantic judge distinct from the four systems assigns full, partial or zero credit. Only the judge can award partial credit. Missing outputs count as errors. According to the operator's code inspection, the semantic judge receives the field name and the expected and observed texts without system identifiers. The execution assistant reports seeing verdicts without expected values.

The grader uses a populated value directly. Only when it is empty does status determine the comparison text, distinguishing, for example, express negation from silence. Cited sources receive no credit or penalty. A correct value with an incorrect citation can therefore receive full credit.
\newpage
\section{Results and cost}
Contrix led on both measures. It returned 1,158 fully correct fields, eight more than Opus, the nearest comparator. Giving half credit for partial answers narrowed the lead to five points.

Each system has 1,320 possible points. The weighted score is 100 times the sum of full credits and half the partial credits divided by 1,320. Strict accuracy counts full credits alone. We chose the second grading retrospectively for the main analysis because it retains contract-level counts. The first grading survives only in aggregate. Both passes use the same extraction outputs. Regrading on 17 December required no new extraction calls.

\begin{center}\small
\begin{tabular*}{\linewidth}{@{\extracolsep{\fill}}lrrrrr@{}}
\toprule
System & Strict & Weighted & Initial weighted & Initial points & USD est.\\\midrule
Contrix &87.73\%&90.19\%&90.04\%&1,188.5&0.20\\
Opus 5.5 &87.12\%&89.81\%&89.55\%&1,182.0&3.33\\
Astra (GPT-6.2)&86.74\%&89.58\%&89.47\%&1,181.0&4.29\\
Sonnet 4.6 &86.52\%&89.13\%&88.75\%&1,171.5&1.88\\\bottomrule
\end{tabular*}
\end{center}
\textbf{Table 1.} Strict and weighted scores use the second grading. Initial columns show the first grading of the final run. The original margin over Opus was 6.5 points (0.49 percentage points). On regrading it was 5 points (0.38 percentage points). The ordering persisted, but two passes cannot characterize the distribution of grader variability.

\begin{center}\small
\begin{tabular*}{\linewidth}{@{\extracolsep{\fill}}lrrrrr@{}}
\toprule
System & Full & Partial & Wrong & Weighted points & Mean full / case\\\midrule
Contrix &1,158&65&97&1,190.5&38.60\\
Opus 5.5 &1,150&71&99&1,185.5&38.33\\
Astra &1,145&75&100&1,182.5&38.17\\
Sonnet 4.6 &1,142&69&109&1,176.5&38.07\\\bottomrule
\end{tabular*}
\end{center}
\textbf{Table 2.} Second grading. All 120 contract--system records reconcile to 44 verdicts each. For example, Contrix earned 32.5 additional points from 65 partial verdicts. The strict measure was specified in the earlier protocol. First-pass strict counts were unavailable.

\section{Inference expenditure}
\begin{center}\small
\begin{tabular*}{\linewidth}{@{\extracolsep{\fill}}lrrrr@{}}
\toprule
System & Input tokens & Output tokens & USD/million (in/out) & Estimated USD \\\midrule
Contrix &892,482&105,052&0.15 / 0.60&0.196904\\
Opus 5.5 &139,572&138,637&4 / 20&3.331028\\
Astra &86,876&89,944&8 / 40&4.292768\\
Sonnet 4.6 &109,682&103,705&3 / 15&1.884621\\\bottomrule
\end{tabular*}
\end{center}
\textbf{Table 3.} Token counts multiplied by the reported rates. Contrix processed 6.39 times as many input tokens as Opus, yet its estimated inference cost was 94.1\% lower. Across the three comparisons, lower token prices more than offset the additional volume.

Summing unrounded charges gives USD 9.7053205, or USD 9.71. The displayed costs sum to USD 9.70 because each row is rounded separately. No explicit caching was configured. Provider-side caching was not verified. Estimates exclude development, grading and fully allocated operating costs.
\newpage
\section{Development history and exposure}
On 15 December a Contrix export error caused one field type to be misread. Fixing it raised the recorded score from 78.4\% to 80.3\% without changing baseline results. After seeing the scores, the team revised the reference for the contract subject to match the requested one-sentence scope. The operator reports preserving the earlier key and making no further changes to references or ingestion.
\begin{center}\small
\begin{tabular*}{\linewidth}{@{\extracolsep{\fill}}lrrr@{}}
\toprule
System & Before revision & After revision & Subject correct (of 30)\\\midrule
Contrix &80.3\%&82.0\%&0 to 23\\
Opus &87.0\%&86.4\%&8 to 3\\
Astra &87.7\%&86.7\%&8 to 4\\
Sonnet &85.5\%&85.4\%&9 to 9\\\bottomrule
\end{tabular*}
\end{center}
The revision favored Contrix, yet it still trailed all three baselines immediately afterward (82.0\% versus 85.4--86.7\%). The ranking changed only after further development. The operator reports, based on development notes, a separate model review of the reference using contract text without system responses. We have no independent human assessment of the change.

Developers used verdicts on H-003, H-004, H-005, H-010, H-019, H-020, H-022 and H-028 to select rules for fields such as contract type, payment deadlines and renewal. They evaluated changes across all 30 cases before the final run. The individual effects of these changes cannot be separated.

The execution assistant reports never viewing reference values. Field verdicts still informed development. Freezing code for the final run did not restore an independent test set.
\section{Sensitivity to case selection}
We linked all 50 document hashes to the original family manifest. Eight directly used cases span six families. Removing their four remaining variants leaves 18 cases from nine families. All subgroup scores below use the second grading.
\begin{center}\small
\begin{tabular*}{\linewidth}{@{\extracolsep{\fill}}lrrrrr@{}}
\toprule
Subset & Cases & Contrix & Opus & Astra & Sonnet\\\midrule
Directly used &8&88.07\%&87.78\%&89.06\%&85.51\%\\
Other cases &22&90.96\%&90.55\%&89.77\%&90.44\%\\
Other families only &18&91.79\%&91.22\%&90.03\%&91.73\%\\\bottomrule
\end{tabular*}
\end{center}
\textbf{Table 4.} Contrix led on the 22 cases outside direct tuning (90.96\%) and on the 18 remaining after excluding entire tuning families (91.79\%). In the latter subset, Contrix earned 727 of 792 points and Sonnet 726.5. Astra led on the eight tuning cases. Both exclusions are sensitivity checks because all cases entered intermediate evaluation.
\section{Paired uncertainty}
For each baseline we averaged the two within-family score differences, then resampled 15 families with replacement, keeping systems paired. We used 100,000 draws (NumPy PCG64, seed 20261217) and the 2.5th and 97.5th percentiles of the mean difference. These exploratory intervals describe sensitivity to family composition conditional on the saved outputs and second grading.
\newpage
\section{Interpretation and limitations}
\begin{center}\small
\begin{tabular*}{\linewidth}{@{\extracolsep{\fill}}lrrr@{}}
\toprule
Comparator & Wins / ties / losses & Gap (pp) & 95\% family interval (pp)\\\midrule
Opus 5.5 &14 / 6 / 10&+0.38&$-0.57$ to $+1.36$\\
Astra &16 / 7 / 7&+0.61&$-0.42$ to $+1.70$\\
Sonnet 4.6 &17 / 6 / 7&+1.06&$-0.19$ to $+2.35$\\\bottomrule
\end{tabular*}
\end{center}
\textbf{Table 5.} Contract outcomes from the perspective of Contrix. Gaps are Contrix minus comparator in percentage points (pp). The intervals are pointwise and do not adjust for multiple comparisons.

Each interval includes zero. For Opus, for example, the resampled differences extend from a small disadvantage for Contrix to a lead of more than one percentage point. An equivalence conclusion would require a justified margin and a study designed to test it. The observed ranking alone cannot establish superiority.

The 15 families are a small synthetic sample. Resampling cannot remove selection effects from repeated evaluation, account for uncertain reference quality or capture variation across new model calls. Manual testing of individual changes does not establish independent expert review of annotations. The corpus provides limited evidence on difficult scans, successive amendments and real drafting practices.

\section{Reproducibility and disclosure}
The analysis uses a document manifest, a 44-field schema, execution records, initial aggregate scores and a second-pass verdict file. The latter contains counts for each contract and system without reference values. It permits reconstruction of the second-pass totals and paired comparisons. The first grading file was lost when temporary storage was cleared. Its aggregate scores cannot be audited at contract level. Regrading the same responses measures sensitivity to the grader, not reproducibility of extraction.

Wendell dos Santos Souza founded Atrix Core Tecnologia Ltda., which develops Contrix. The implementation is proprietary. This commercial interest and the use of feedback during development make independent replication particularly important.

\section{Conclusion}
Contrix achieved the highest weighted score in both grading passes and the highest strict accuracy in the pass with retained field counts. Its estimated inference cost was 89.6--95.4\% lower than that of the three frontier model configurations. Contrix retained the lead outside the families used for direct tuning.

These findings make specialized systems built on open-weight models a promising, cost-efficient option for structured contract extraction. The next test is whether the same cost advantage and competitive scores persist on new contract families with independently reviewed references.

\end{document}